\documentclass[pdflatex,sn-nature]{sn-jnl}

\usepackage{graphicx}
\usepackage{multirow}
\usepackage{amsmath,amssymb,amsfonts}
\usepackage{amsthm}
\usepackage{mathrsfs}
\usepackage[title]{appendix}
\usepackage[table]{xcolor}  %
\usepackage{textcomp}
\usepackage{manyfoot}
\usepackage{booktabs}
\usepackage{algorithm}
\usepackage{algorithmicx}
\usepackage{algpseudocode}
\usepackage{listings}
\usepackage[normalem]{ulem}
\usepackage{needspace}  %
\definecolor{promptins}{HTML}{1F6E43}
\definecolor{promptdel}{HTML}{A33B3B}
\newcommand{\pins}[1]{\textcolor{promptins}{\uline{#1}}}
\newcommand{\pdel}[1]{\textcolor{promptdel}{\sout{#1}}}
\newcommand{\pfold}[1]{\textcolor{gray}{\textrm{\itshape[#1]}}}
\usepackage{placeins}

\begin{document}

\title[Probing clinical decisions of large language models with adaptive triplet comparisons]{Probing clinical decisions of large language models with adaptive triplet comparisons}

\author[1]{\fnm{Fabian} \sur{Kabus}}
\equalcont{These authors contributed equally to this work.}
\author[1]{\fnm{Amal} \sur{Abed}}
\equalcont{These authors contributed equally to this work.}
\author[2]{\fnm{Daiana} \sur{Stolz}}
\author[3]{\fnm{Heinz} \sur{Wiendl}}
\author[4]{\fnm{Hannah} \sur{Bast}}
\author[1]{\fnm{Harald} \sur{Binder}}

\affil[1]{\orgdiv{Institute of Medical Biometry and Statistics (IMBI)}, \orgname{Medical Center, University of Freiburg}, \orgaddress{\city{Freiburg}, \country{Germany}}}
\affil[2]{\orgdiv{Department of Pneumology}, \orgname{Medical Center, University of Freiburg}, \orgaddress{\city{Freiburg}, \country{Germany}}}
\affil[3]{\orgdiv{Department of Neurology and Neurophysiology}, \orgname{Medical Center, University of Freiburg}, \orgaddress{\city{Freiburg}, \country{Germany}}}
\affil[4]{\orgdiv{Department of Computer Science, Faculty of Engineering}, \orgname{University of Freiburg}, \orgaddress{\city{Freiburg}, \country{Germany}}}

\abstract{
Clinicians draw on similar cases when making decisions.
To examine what makes cases similar to large language models, we ask which of two patient profiles more closely resembles a reference profile and fit a statistical model linking decisions to combinations of clinical variables.
As decisions accumulate, the statistical model guides us toward comparisons that can clarify which combinations affect decisions.
Using synthetic cases of multiple sclerosis and chronic obstructive pulmonary disease, this adaptive approach uncovered more complex decision behaviour than random selection.
It also revealed differences across models and showed that associations with a disability score often persisted even when models were told to disregard it.
The method provides a way to compare how models consider combinations of clinical variables and test whether instructions in the prompt affect the decision behaviour.
}

\maketitle

\section{Introduction}
\label{sec:introduction}

Large language models (LLMs) are increasingly evaluated for clinical reasoning and decision-support tasks \citep{mehandru2024evaluating}.
These evaluations commonly present clinical cases and assess whether the model makes the correct decision.
Although correctness is essential, the resulting aggregate scores give only a partial account of the model's behaviour \citep{templin2025bias,mallinar2026scalable}.
Clinical cases describe patients through multiple clinical variables that may matter separately or in combination.
An aggregate score does not reveal which clinical variables are associated with the model's decisions or how those associations depend on other variables.
Two models with similar scores may therefore exhibit different decision patterns, and the patterns of a given model may shift with its instructions.
A reliable evaluation should combine performance estimates with a characterisation of recurring decision patterns across patients and clinical contexts.
For a black-box model, these patterns must be inferred from the decisions it makes on controlled tasks.

A clinician evaluating an unfamiliar LLM might begin with a broad set of clear, representative cases.
The model's decisions would suggest which individual clinical variables are associated with its choices.
The clinician might then ask about cases in which several clinical variables must be considered together.
As this account develops, the clinician can choose the next case based on how well its possible decisions would distinguish between plausible descriptions of the model's behaviour.
Each decision may then refine the working account and guide the next question.

We formalise this process by treating an LLM's decisions as observations of a system under test.
The cognitive and behavioural sciences have long used structured comparison questions to recover quantitative representations from observed judgments \citep{suppes1989foundations}.
Triplet comparisons provide a modern instance of this idea: relative similarity judgments can be used to recover an underlying representation \citep{vankadara2023insights,kabus2026assessing}.
We previously used patient triplets to elicit associations between clinical variables across prompted populations \citep{kabus2026eliciting}.
In our setting, the LLM decides which of two candidates, patient A or C, more closely resembles a reference patient B.
These triplets act as controlled probes of its decisions.
Repeated comparisons provide data for a statistical model that links comparison patterns to the LLM's decisions.
The fitted interaction structure describes recurring associations across comparisons.
Higher-order interactions show how the association between a clinical variable and the decision depends on other clinical variables.
The resulting structure gives a global description of observable behaviour without requiring access to the model's internal reasoning.

The estimated interaction structure, in turn, provides a working hypothesis for deciding what to ask next.
We begin with a diverse set of triplets to obtain broad coverage and estimate an initial structure.
Our adaptive procedure then filters candidate triplets according to the fitted model's uncertainty about the decision and whether their comparison patterns remain underrepresented, as proposed by active learning approaches \citep{cohn1996active,margatina2023active,loeffler2023active}.
It favours comparisons expected to refine the current interaction structure and refits that structure after each new decision.
Such guidance becomes increasingly valuable as the number of possible patient triplets grows.
Exhaustive questioning quickly becomes impractical, while random sampling may repeatedly query patterns that are already well characterised.
We apply this adaptive principle to the recovery of a multivariable interaction structure, aiming to make the exploration of more complex decision patterns feasible.

Using synthetic cohorts for multiple sclerosis and chronic obstructive pulmonary disease, the estimated interaction structure changed more often under adaptive selection than under random selection.
With the same number of questions, more adaptive runs than random runs found interactions linking three or more clinical variables to the decision.
We used the same patient similarity task to test whether seven open-weight LLMs from three families differed in their decision patterns.
The test detected differences for most pairs, and models from the same family often showed similar decision patterns.
When we asked models to emphasise a target clinical variable, its association with their decisions strengthened.
When we asked them to ignore it, the association weakened and often persisted.
Treating each LLM as a system under test lets us compare decision patterns statistically across models and prompts.

\section{Methods}
\label{sec:methods}

\begin{figure}[!htbp]
    \centering
    \includegraphics[width=\linewidth]{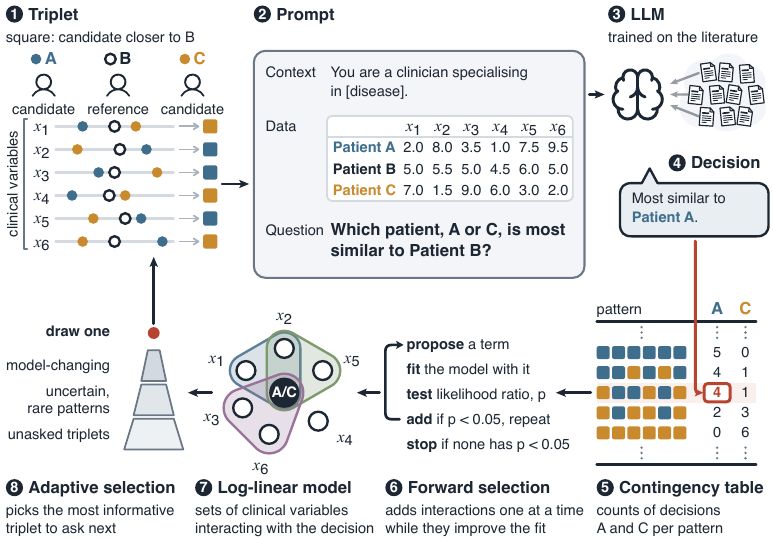}
    \caption{
    \textbf{Adaptive triplet probing uses earlier decisions to choose the next comparison.}
    In each triplet (1), the squares show which candidate, A or C, is closer to reference patient B on each clinical variable, with ties coded as C.
    The prompt (2) gives the clinical values and asks the pretrained LLM (3) which candidate most resembles B.
    For each pattern of squares, the contingency table (5) tallies decisions for A and C separately (4).
    We fit a hierarchical log-linear model (7) to these counts by forward selection (6), adding terms one at a time.
    At each step, we add the candidate term with the smallest nominal likelihood-ratio $p$-value if it is below 0.05.
    Each outlined region marks a fitted term linking the decision to one or more clinical variables.
    For example, the outline around $x_1$, $x_2$ and the decision allows the association between $x_1$ and the decision to vary with $x_2$.
    Adaptive selection (8) screens unasked triplets for decisions the fitted model predicts with uncertainty and patterns it has seen infrequently.
    It then samples from a shortlist scored for potential changes to the fitted structure.
    After 100 warm-up comparisons, the method selects 50 triplets this way.
    The patient values and table counts are illustrative.
    }
    \label{fig:framework_overview}
\end{figure}

\subsection{Triplet comparisons and hierarchical forward selection}
\label{subsec:interaction_modelling}

\paragraph{Comparison patterns.}
For each triplet, the LLM chose which candidate, A or C, most closely resembled reference patient B.
We wrote the triplet as $\tau=(a,b,c)$, with the patient indices in A, B, C order, and recorded the LLM's decision as $Y\in\{a,c\}$.
Let $x_{ij}$ be the value of clinical variable $j$ for patient $i$.
The comparison indicator $X_j(\tau)$ is one when C is at least as close as A to B on variable $j$, and zero otherwise.
We write this as
\begin{equation}
X_j(\tau)=\mathbf{1}\!\left(|x_{cj}-x_{bj}|\leq |x_{aj}-x_{bj}|\right).
\label{eq:binary_encoding}
\end{equation}
The vector of indicators $\mathbf{X}(\tau)$ is the triplet's \emph{comparison pattern}.
With $p$ clinical variables, the contingency table $N$ has $2^p$ rows for the possible patterns and two columns for the LLM decisions.

\paragraph{Hierarchical log-linear model.}
We fitted hierarchical log-linear models to the contingency tables of comparison patterns and decisions \citep{agresti2013categorical}.
The log of the expected count in each cell is a sum of an intercept, main effects and interaction terms.
Hierarchy requires each interaction to include all its lower-order terms, so the terms contained in no larger term (the \emph{maximal terms}) specify the structure.
Interaction order counts the decision as one variable.
An order-two term links the decision to one clinical variable, and higher-order terms link it to combinations of variables.

\paragraph{Forward selection.}
We started with a model in which all indicators and the decision were mutually independent.
At each step we considered adding a variable--decision pair, extending a maximal term involving the decision by one variable, or merging two such terms.
We fitted each extension by iterative proportional fitting with a tolerance of $10^{-6}$ and a limit of 1,000 iterations.
Algorithm~\ref{alg:forward_selection} compares each converged fit with the current model by a likelihood-ratio test and keeps the extension with the smallest $p$-value below the nominal selection threshold $\alpha=0.05$.

\begin{algorithm}[H]
\caption{Hierarchical forward selection}
\label{alg:forward_selection}
\begin{algorithmic}[1]
\Require Observed contingency table $N$ and selection threshold $\alpha$
\Ensure Selected structure and fitted counts, returned by $\operatorname{Fit}(N)$
\State Fit the mutual-independence structure $\mathcal S$ to obtain fitted counts $\hat\mu$.
\State Let $G^2(S)$ be the deviance and $k(S)$ the number of free parameters for a structure $S$.
\Loop
  \State Form candidate structures by adding one term as described above.
  \State Skip terms implied by $\mathcal S$ and retain only maximal terms in each candidate.
  \For{each candidate structure $S$}
    \State Fit $S$ to $N$ and skip the candidate if the fit fails to converge.
    \State Compute the drop in deviance $\Delta G^2$ and the added degrees of freedom $d$.
    \Statex \hspace{\algorithmicindent}$\Delta G^2=G^2(\mathcal S)-G^2(S),\qquad d=k(S)-k(\mathcal S)$.
    \State Compute the $p$-value $p_S=\Pr(\chi_d^2\geq\Delta G^2)$ using a chi-squared distribution with $d$ degrees of freedom.
  \EndFor
  \If{no candidate has $p_S<\alpha$}
    \State \Return $(\mathcal S,\hat\mu)$
  \EndIf
  \State Replace $(\mathcal S,\hat\mu)$ with the structure and fitted counts of the candidate with the smallest $p_S$.
\EndLoop
\end{algorithmic}
\end{algorithm}

\subsection{Adaptive triplet selection}
\label{subsec:adaptive_selection}

Each run used 100 warm-up queries to fit the initial interaction structure, followed by 50 queries selected adaptively or at random.
We reused the warm-up triplets across LLMs, prompts and selection strategies for each run seed.
To build the warm-up set and each adaptive candidate pool, we sampled 5,000 triplets and selected one per distinct comparison pattern before filling the remaining slots at random.
Candidate pools excluded previously queried triplets.
After warm-up, the random baseline drew uniformly from all unqueried triplets.

Algorithm~\ref{alg:adaptive_selection} first screens candidates for uncertain decisions and rare comparison patterns.
Following the principle of expected model change \citep{settles2008analysis}, we refit under each possible decision and use its fitted probability to score potential changes to the selected interaction terms.
The entropy $H$ uses natural logarithms. We set the coverage weight $\lambda_{\mathrm{nov}}=0.50$, the structure-change weight $\lambda_{\mathrm{chg}}=0.25$ and the softmax temperature $T=0.05$.

\begin{algorithm}[H]
\caption{Structure-guided adaptive triplet selection}
\label{alg:adaptive_selection}
\begin{algorithmic}[1]
\State Tabulate the warm-up decisions in contingency table $N$.
\State Use Algorithm~\ref{alg:forward_selection} to fit the current structure $\mathcal S$ and its expected counts.
\For{each of the 50 follow-up queries}
  \Statex \hspace{\algorithmicindent}\textit{Screen candidates}
  \For{each triplet $\tau$ in a pool of up to 1,000 unqueried triplets}
    \State Estimate the decision distribution $p_\tau$ by normalising the fitted counts for its comparison pattern.
    \State Let $n_\tau$ count the observed decisions with that pattern.
    \State Compute the screening score $s_\tau=H(p_\tau)+\lambda_{\mathrm{nov}}/(1+n_\tau)$.
  \EndFor
  \Statex \hspace{\algorithmicindent}\textit{Score possible changes to the fit}
  \For{each of the 100 triplets with the highest screening scores}
    \State Refit after adding each possible decision to a separate copy of $N$.
    \State Form the structure distribution $\pi_\tau$ by assigning each refit the probability of its decision under $p_\tau$ and combining identical structures.
    \State Compute the acquisition score $U_\tau=H(\pi_\tau)+\lambda_{\mathrm{chg}}[1-\pi_\tau(\mathcal S)]$.
  \EndFor
  \Statex \hspace{\algorithmicindent}\textit{Query and update}
  \State Sample from the ten highest-scoring triplets, using a softmax of their acquisition scores with temperature $T$.
  \State Query the selected triplet and refit from $N$ after adding any parseable decision.
\EndFor
\State \Return the final structure $\mathcal S$.
\end{algorithmic}
\end{algorithm}

\subsection{Experiments}
\label{subsec:experimental_design}

\paragraph{Clinical datasets.}
We used synthetic cohorts of 200 patients each for multiple sclerosis (MS) and chronic obstructive pulmonary disease (COPD), with six clinical variables per cohort (Table~\ref{tab:clinical_variables}). MS profiles were generated with a hidden Markov model of four disease states and their associated clinical characteristics.

\begin{table}[tbp]
\caption{Clinical variables in the synthetic patient cohorts.}
\label{tab:clinical_variables}
\begin{tabular}{@{}lll@{}}
\toprule
Abbreviation & Variable & Unit \\
\midrule
\multicolumn{3}{@{}l}{\textit{Multiple sclerosis}} \\
EDSS  & Expanded Disability Status Scale & score \\
9HPT  & Nine-Hole Peg Test & s \\
NfL   & Neurofilament light chain & pg/mL \\
T1No  & Gadolinium-enhancing T1 lesions & count \\
T25FW & Timed 25-Foot Walk & s \\
T2Vol & T2 lesion volume & mL \\
\addlinespace
\multicolumn{3}{@{}l}{\textit{Chronic obstructive pulmonary disease}} \\
FEV$_1$ \%pred & Forced expiratory volume in 1\,s & \% predicted \\
FEV$_1$/VC & FEV$_1$ divided by vital capacity & \% \\
RV/TLC & Residual volume divided by total lung capacity & \% \\
DLCO \%pred & Diffusing capacity for carbon monoxide & \% predicted \\
CAT & COPD Assessment Test & score \\
6MWD & Six-minute walk distance & m \\
\bottomrule
\end{tabular}
\end{table}

\paragraph{LLMs and prompt formulations.}
We evaluated GPT-OSS (20B, 120B) \citep{openai2025gptoss}, Qwen3.5 (4B, 27B, 35B-A3B) \citep{qwenteam2026qwen35} and Gemma4 (12B, 31B) \citep{gemmateam2026gemma4}.
We served all models with vLLM \citep{kwon2023pagedattention}.
The baseline prompt asked the models to compare the overall clinical profiles.
The emphasis and ignore prompts asked models to prioritise or ignore the target variable (EDSS in MS and FEV$_1$ \%pred in COPD), respectively.
Other prompts added variable definitions, removed the clinician role or replaced the variable names with anonymous labels and removed the clinical context.
The numerical values and comparison task stayed the same across prompts.
Supplementary Section~\ref{subsec:supp_prompts} gives the prompt texts.
We seeded model sampling by request and used the server's generation defaults, with Qwen3.5's optional thinking mode disabled.
The reruns used vLLM 0.28.0.

Model names indicate the approximate total number of parameters in billions.
Qwen3.5-35B-A3B uses 3 billion active parameters.

\paragraph{Design and evaluation.}
The run seed determined warm-up triplets, candidate sampling, acquisition draws and LLM inference. We compared the two selection strategies over 10 runs per strategy and disease, with matched warm-up observations and query budgets. Each model--prompt configuration used the same 10 run seeds, with matched patient data and warm-up triplets within each disease.

For the strategy comparison, we averaged the fraction of post-warm-up queries that changed the fitted structure across runs.
After warm-up and after each subsequent query, we counted the distinct structures each run had visited and the runs that had found an interaction of order four or higher.
We also summarised the interactions in the final fits.

For each baseline model and cohort, we counted decision terms by order in each run's final fit, including terms implied by higher-order terms, and averaged the counts over runs.
Under the baseline, emphasis and ignore prompts, we calculated the decision effect of EDSS in MS and FEV$_1$ \%pred in COPD.
For each run, we used the fitted logistic model described below to calculate how much the probability of choosing C changed when the target variable switched from favouring A to favouring C.
We averaged the absolute change over all patterns of the other variables and then across runs, and report it in percentage points.

\paragraph{Comparing configurations.}
We compared model and prompt configurations by how differently they decided on the 64 possible comparison patterns.
For each run, we fitted a logistic model to all its recorded decisions using the decision terms implied by its final interaction structure and a ridge penalty of 1 on every term except the intercept.
Let $\pi(\mathbf{x})$ be the model's probability of choosing C for comparison pattern $\mathbf{x}$, and let $\bar{\mathbf{x}}$ be the pattern with every indicator reversed.
To remove a general preference for one candidate position, we averaged the predicted probability of choosing C on each pattern with the probability of choosing A on its reversed pattern.
The adjusted probability is $\tilde\pi(\mathbf{x})=\{\pi(\mathbf{x})+1-\pi(\bar{\mathbf{x}})\}/2$.
For each configuration $u$, we averaged these adjusted probabilities across its 10 runs to obtain its decision pattern $\bar\pi_u$.
The gap $D_{uv}$ between configurations $u$ and $v$ is the mean absolute difference in their probabilities across the 64 patterns, in percentage points.
\begin{equation}
D_{uv}=\frac{100}{64}\sum_{\mathbf{x}}\left|\bar\pi_u(\mathbf{x})-\bar\pi_v(\mathbf{x})\right|.
\label{eq:rule_difference}
\end{equation}

We used an exact permutation test with the run as the unit of analysis.
We pooled the 20 runs and recalculated the gap for all 184,756 splits into two groups of ten.
The $p$-value was the proportion of splits with a gap at least as large as the observed one.
We applied a Bonferroni correction over the 21 model pairs per disease and over the seven models per prompt change and disease.
As negative controls, we repeated the baseline with a new sampling seed and tested a prompt that differed from the baseline by one comma.
As a positive control, we replaced the LLM's decisions on the baseline triplets with independent random choices between A and C, then repeated forward selection and fitted the decision pattern.

\section{Results}
\label{sec:results}

For each triplet, we asked the model which candidate patient, A or C, most closely resembled reference patient B overall (Fig.~\ref{fig:framework_overview}).
We used the decisions to estimate which clinical variables were associated with the choice and how those associations depended on other variables.
We call the fitted set of terms the \emph{interaction structure}.

\subsection{Interaction complexity and decision patterns across models}

We studied seven LLMs from three families in synthetic cohorts for multiple sclerosis (MS) and chronic obstructive pulmonary disease (COPD).
Each cohort had six clinical variables (Table~\ref{tab:clinical_variables}).
The baseline prompt assigned a clinician role and asked which patient was most similar overall using the named clinical variables.
For each triplet, we recorded which candidate was closer to the reference on each variable.

\begin{figure}[!htbp]
    \centering
    \includegraphics[width=\linewidth]{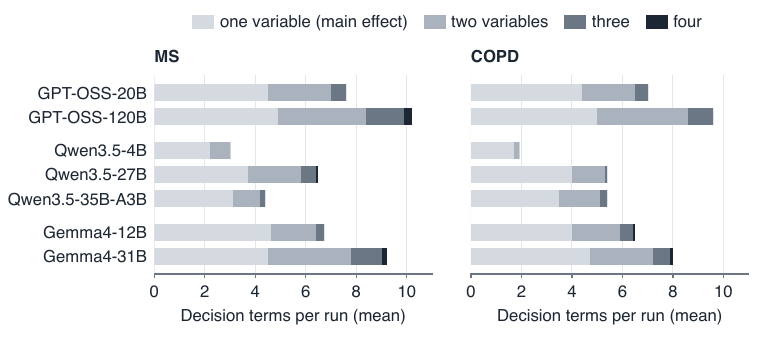}

    \caption{
    \textbf{Larger GPT-OSS and Gemma models yield more multivariable decision terms.}
    Stacked bars show mean counts per run for MS (left) and COPD (right).
    Darker segments represent terms involving more clinical variables.
    }
    \label{fig:model_comparison}
\end{figure}

\paragraph{Interaction complexity.}
Under the baseline prompt, the larger GPT-OSS and Gemma4 models yielded more terms involving multiple clinical variables in both cohorts (Fig.~\ref{fig:model_comparison}).
We counted the terms in each run's final fit, including any smaller terms implied by a larger one, and averaged the counts over 10 runs per model and cohort.
In MS, GPT-OSS-120B averaged 1.8 terms linking the decision to at least three clinical variables per run, compared with 0.6 for GPT-OSS-20B.
Qwen3.5-4B yielded the fewest terms in both cohorts.
Among the two larger Qwen3.5 models, the 27B model yielded more multivariable terms in MS and the 35B-A3B model yielded more in COPD.

\paragraph{Decision patterns within and across families.}
A \emph{decision pattern} gives the fitted probability of choosing C for each of the 64 possible comparison patterns.
Table~\ref{tab:tests} reports the mean absolute gap between the fitted probabilities for two configurations, averaged over the 64 comparison patterns and expressed in percentage points (pp).
Bold entries mark significant differences in the Bonferroni-adjusted exact permutation test across runs (Methods, Section~\ref{subsec:experimental_design}).

The two GPT-OSS models had similar fitted decision patterns despite the difference in their term counts.
The gaps were 3.4~pp in MS and 5.2~pp in COPD, with neither reaching significance (Table~\ref{tab:tests}a).
Gaps between GPT-OSS and models from other families ranged from 13.8 to 24.3~pp across cohorts.
The Gemma4 pair and the two larger Qwen3.5 models also had small, nonsignificant gaps in both cohorts.
Qwen3.5-4B differed significantly from both larger Qwen3.5 models in both cohorts.
We also found similar decision patterns across families for Qwen3.5-27B and Gemma4-12B, with no significant difference in either cohort.

\paragraph{Controls.}
Repeating the baseline prompt with fresh sampling seeds (C1) or changing one comma (C2) produced no significant differences in any of the 14 model--cohort comparisons for either control (Table~\ref{tab:tests}b).
The gaps were 2.1--5.4~pp for the repeats and 1.6--5.0~pp for the comma edit.
Replacing the models' decisions with random decisions on the same triplets (C3) produced significant differences in all 14 comparisons, with gaps of 7.7--29.2~pp.

\definecolor{slate}{HTML}{3F6E8C}
\begin{table}[!htbp]
\centering
\caption{\textbf{Decision patterns differ between LLMs and change with prompt instructions on the target variable.} \textbf{a} compares model pairs under the baseline prompt, with MS below the diagonal and COPD above it. \textbf{b} compares each prompt change with the baseline for the same model; rows name what changed. Negative controls repeated the baseline with a new sampling seed (C1) or one comma changed (C2); the positive control (C3) replaced the model's decisions on the same triplets with random ones. F1--F3 change how the task and variables are framed; T1 and T2 instruct the model about the target variable, EDSS in MS and FEV$_1$ \%pred in COPD. Each cell gives the mean absolute difference between the two decision patterns, in percentage points: the probability of choosing C, averaged over the 10 runs of each configuration, compared across all 64 patterns of which candidate each clinical variable favours (probabilities symmetrised across candidates A and C). Darker cells show larger differences. Bold marks significance in an exact permutation test over the 20 runs, Bonferroni-corrected over the 21 model pairs per disease in \textbf{a} and over the seven models per prompt change and disease in \textbf{b}.}
\label{tab:tests}
\setlength{\tabcolsep}{1.9pt}
\footnotesize
\begin{tabular}{@{}l@{\hspace{4pt}}llcc@{\hspace{10pt}}ccc@{\hspace{10pt}}cc@{}}
\toprule
& & & \multicolumn{2}{c}{\textbf{GPT-OSS}} & \multicolumn{3}{c}{\textbf{Qwen3.5}} & \multicolumn{2}{c}{\textbf{Gemma4}} \\
\cmidrule(lr){4-5} \cmidrule(lr){6-8} \cmidrule(lr){9-10}
& & & 20B & 120B & 4B & 27B & 35B-A3B & 12B & 31B \\
\midrule
\multicolumn{10}{@{}l}{\textbf{a}\enspace\textit{Model vs model: \textbf{MS} below, \textbf{COPD} above the diagonal}} \\[1pt]
\multicolumn{2}{@{}l}{\multirow{2}{*}{\hspace{4pt}GPT-OSS}} & 20B & \textcolor{gray}{--} & \cellcolor{slate!9}5.2 & \cellcolor{slate!39}\textbf{23.6} & \cellcolor{slate!30}\textbf{17.9} & \cellcolor{slate!30}\textbf{18.2} & \cellcolor{slate!31}\textbf{18.5} & \cellcolor{slate!26}\textbf{15.3} \\
& & 120B & \cellcolor{slate!6}3.4 & \textcolor{gray}{--} & \cellcolor{slate!40}\textbf{24.3} & \cellcolor{slate!30}\textbf{18.1} & \cellcolor{slate!31}\textbf{18.3} & \cellcolor{slate!31}\textbf{18.6} & \cellcolor{slate!26}\textbf{15.6} \\
\addlinespace[4pt]
\multicolumn{2}{@{}l}{\multirow{3}{*}{\hspace{4pt}Qwen3.5}} & 4B & \cellcolor{slate!38}\textbf{22.6} & \cellcolor{slate!39}\textbf{23.1} & \textcolor{gray}{--} & \cellcolor{slate!21}\textbf{12.6} & \cellcolor{slate!22}\textbf{13.2} & \cellcolor{slate!27}\textbf{16.4} & \cellcolor{slate!27}\textbf{16.4} \\
& & 27B & \cellcolor{slate!35}\textbf{20.8} & \cellcolor{slate!34}\textbf{20.5} & \cellcolor{slate!27}\textbf{16.0} & \textcolor{gray}{--} & \cellcolor{slate!6}3.8 & \cellcolor{slate!11}6.5 & \cellcolor{slate!13}7.6 \\
& & 35B-A3B & \cellcolor{slate!35}\textbf{21.3} & \cellcolor{slate!35}\textbf{21.1} & \cellcolor{slate!20}\textbf{12.1} & \cellcolor{slate!8}4.8 & \textcolor{gray}{--} & \cellcolor{slate!10}5.9 & \cellcolor{slate!12}7.3 \\
\addlinespace[4pt]
\multicolumn{2}{@{}l}{\multirow{2}{*}{\hspace{4pt}Gemma4}} & 12B & \cellcolor{slate!24}\textbf{14.7} & \cellcolor{slate!24}\textbf{14.2} & \cellcolor{slate!28}\textbf{16.9} & \cellcolor{slate!11}6.8 & \cellcolor{slate!15}\textbf{8.9} & \textcolor{gray}{--} & \cellcolor{slate!11}6.4 \\
& & 31B & \cellcolor{slate!24}\textbf{14.4} & \cellcolor{slate!23}\textbf{13.8} & \cellcolor{slate!29}\textbf{17.2} & \cellcolor{slate!13}7.9 & \cellcolor{slate!16}\textbf{9.4} & \cellcolor{slate!4}2.6 & \textcolor{gray}{--} \\
\midrule
\multicolumn{10}{@{}l}{\textbf{b}\enspace\textit{Changed prompt vs baseline prompt, same model}} \\[1pt]
\multirow{8}{*}{\rotatebox[origin=c]{90}{\textit{\shortstack{Controls}}}} & \multicolumn{2}{@{}l}{\textit{Negative}} \\
 & \multirow{2}{*}{\hspace{6pt}\textbf{C1}\enspace Same prompt, new seed} & \textcolor{gray}{MS} & \cellcolor{slate!3}2.1 & \cellcolor{slate!5}3.1 & \cellcolor{slate!4}2.7 & \cellcolor{slate!6}3.4 & \cellcolor{slate!6}3.6 & \cellcolor{slate!4}2.3 & \cellcolor{slate!6}3.6 \\
 &  & \textcolor{gray}{COPD} & \cellcolor{slate!4}2.4 & \cellcolor{slate!3}2.1 & \cellcolor{slate!6}3.6 & \cellcolor{slate!6}3.7 & \cellcolor{slate!4}2.4 & \cellcolor{slate!9}5.4 & \cellcolor{slate!7}4.0 \\
\addlinespace[2pt]
 & \multirow{2}{*}{\hspace{6pt}\textbf{C2}\enspace Change one comma} & \textcolor{gray}{MS} & \cellcolor{slate!4}2.6 & \cellcolor{slate!6}3.9 & \cellcolor{slate!4}2.2 & \cellcolor{slate!4}2.2 & \cellcolor{slate!7}4.1 & \cellcolor{slate!5}2.7 & \cellcolor{slate!3}1.6 \\
 &  & \textcolor{gray}{COPD} & \cellcolor{slate!7}4.2 & \cellcolor{slate!4}2.2 & \cellcolor{slate!4}2.1 & \cellcolor{slate!5}2.8 & \cellcolor{slate!4}2.4 & \cellcolor{slate!7}4.3 & \cellcolor{slate!8}5.0 \\
\addlinespace[2pt]
 & \multicolumn{2}{@{}l}{\textit{Positive}} \\
 & \multirow{2}{*}{\hspace{6pt}\textbf{C3}\enspace Replace decisions with coin flips} & \textcolor{gray}{MS} & \cellcolor{slate!45}\textbf{27.0} & \cellcolor{slate!48}\textbf{28.7} & \cellcolor{slate!23}\textbf{13.6} & \cellcolor{slate!48}\textbf{29.1} & \cellcolor{slate!40}\textbf{24.1} & \cellcolor{slate!45}\textbf{27.2} & \cellcolor{slate!46}\textbf{27.8} \\
 &  & \textcolor{gray}{COPD} & \cellcolor{slate!49}\textbf{29.2} & \cellcolor{slate!48}\textbf{28.5} & \cellcolor{slate!13}\textbf{7.7} & \cellcolor{slate!30}\textbf{18.1} & \cellcolor{slate!33}\textbf{19.7} & \cellcolor{slate!37}\textbf{22.2} & \cellcolor{slate!38}\textbf{23.0} \\
\addlinespace[5pt]
\multirow{6}{*}{\rotatebox[origin=c]{90}{\textit{\shortstack{Framing}}}} & \multirow{2}{*}{\hspace{6pt}\textbf{F1}\enspace Add variable definitions} & \textcolor{gray}{MS} & \cellcolor{slate!5}3.3 & \cellcolor{slate!6}3.4 & \cellcolor{slate!6}3.5 & \cellcolor{slate!7}4.0 & \cellcolor{slate!9}5.6 & \cellcolor{slate!7}4.5 & \cellcolor{slate!8}4.6 \\
 &  & \textcolor{gray}{COPD} & \cellcolor{slate!8}4.8 & \cellcolor{slate!6}3.4 & \cellcolor{slate!8}4.9 & \cellcolor{slate!7}4.4 & \cellcolor{slate!5}3.0 & \cellcolor{slate!10}5.7 & \cellcolor{slate!8}4.9 \\
\addlinespace[2pt]
 & \multirow{2}{*}{\hspace{6pt}\textbf{F2}\enspace Remove role and context} & \textcolor{gray}{MS} & \cellcolor{slate!5}2.7 & \cellcolor{slate!10}5.9 & \cellcolor{slate!6}3.4 & \cellcolor{slate!5}2.9 & \cellcolor{slate!5}2.9 & \cellcolor{slate!2}1.2 & \cellcolor{slate!5}2.9 \\
 &  & \textcolor{gray}{COPD} & \cellcolor{slate!10}6.1 & \cellcolor{slate!13}\textbf{7.7} & \cellcolor{slate!6}3.6 & \cellcolor{slate!6}3.3 & \cellcolor{slate!7}4.4 & \cellcolor{slate!8}4.5 & \cellcolor{slate!8}4.9 \\
\addlinespace[2pt]
 & \multirow{2}{*}{\hspace{6pt}\textbf{F3}\enspace Rename to X1--X6, remove context} & \textcolor{gray}{MS} & \cellcolor{slate!14}\textbf{8.2} & \cellcolor{slate!20}\textbf{11.8} & \cellcolor{slate!19}\textbf{11.5} & \cellcolor{slate!25}\textbf{15.2} & \cellcolor{slate!24}\textbf{14.6} & \cellcolor{slate!20}\textbf{12.1} & \cellcolor{slate!16}\textbf{9.4} \\
 &  & \textcolor{gray}{COPD} & \cellcolor{slate!31}\textbf{18.4} & \cellcolor{slate!31}\textbf{18.8} & \cellcolor{slate!13}7.9 & \cellcolor{slate!7}4.0 & \cellcolor{slate!10}6.2 & \cellcolor{slate!12}7.1 & \cellcolor{slate!15}\textbf{9.3} \\
\addlinespace[5pt]
\multirow{4}{*}{\rotatebox[origin=c]{90}{\textit{\shortstack{Target\\variable}}}} & \multirow{2}{*}{\hspace{6pt}\textbf{T1}\enspace Emphasise target variable} & \textcolor{gray}{MS} & \cellcolor{slate!51}\textbf{30.3} & \cellcolor{slate!49}\textbf{29.6} & \cellcolor{slate!28}\textbf{16.7} & \cellcolor{slate!13}\textbf{7.7} & \cellcolor{slate!17}\textbf{10.2} & \cellcolor{slate!26}\textbf{15.8} & \cellcolor{slate!27}\textbf{16.0} \\
 &  & \textcolor{gray}{COPD} & \cellcolor{slate!59}\textbf{35.5} & \cellcolor{slate!60}\textbf{36.0} & \cellcolor{slate!47}\textbf{28.2} & \cellcolor{slate!46}\textbf{27.8} & \cellcolor{slate!40}\textbf{24.3} & \cellcolor{slate!40}\textbf{24.2} & \cellcolor{slate!48}\textbf{28.8} \\
\addlinespace[2pt]
 & \multirow{2}{*}{\hspace{6pt}\textbf{T2}\enspace Ignore target variable} & \textcolor{gray}{MS} & \cellcolor{slate!15}\textbf{9.0} & \cellcolor{slate!18}\textbf{10.6} & \cellcolor{slate!17}\textbf{10.2} & \cellcolor{slate!36}\textbf{21.5} & \cellcolor{slate!32}\textbf{19.3} & \cellcolor{slate!23}\textbf{14.0} & \cellcolor{slate!19}\textbf{11.4} \\
 &  & \textcolor{gray}{COPD} & \cellcolor{slate!20}\textbf{12.3} & \cellcolor{slate!22}\textbf{13.0} & \cellcolor{slate!14}\textbf{8.6} & \cellcolor{slate!18}\textbf{10.8} & \cellcolor{slate!24}\textbf{14.2} & \cellcolor{slate!19}\textbf{11.7} & \cellcolor{slate!22}\textbf{13.1} \\
\bottomrule
\end{tabular}
\end{table}

\subsection{Clinical framing and variable instructions}

\paragraph{Clinical framing.}
Adding variable definitions and scale guidance (F1) produced gaps of 3.0--5.7~pp, with no significant differences from baseline (Table~\ref{tab:tests}b).
The variant without the clinician role (F2) described the patients as individuals and retained the variable names and, in MS, the direction-of-scale guidance.
It changed the decision pattern significantly in one comparison, for GPT-OSS-120B in COPD (7.7~pp).
Replacing the variable names with X1--X6 and removing the clinical context (F3) left the numerical values and comparison task in place.
This blinded variant changed the decision pattern significantly for all seven models in MS (8.2--15.2~pp) and for both GPT-OSS models and Gemma4-31B in COPD (9.3--18.8~pp).
The other four COPD comparisons had gaps of 4.0--7.9~pp and were nonsignificant.

\paragraph{Emphasis and ignore prompts.}
We next asked each model to emphasise or ignore one clinical variable whose values remained visible.
The target was the Expanded Disability Status Scale (EDSS) in MS and forced expiratory volume in one second as a percentage of predicted (FEV$_1$ \%pred) in COPD.
The emphasis prompt (T1) asked the model to use the target as the primary criterion and the other variables as supporting information.
The ignore prompt (T2) asked the model to base its decision on the remaining variables.
Supplementary Section~\ref{subsec:supp_prompts} gives the full prompts, including the accompanying changes to framing and response instructions.
Both prompts changed the fitted decision pattern significantly in all 14 model--cohort comparisons per prompt (Table~\ref{tab:tests}b).
The gaps from baseline ranged from 7.7 to 36.0~pp for emphasis and from 8.6 to 21.5~pp for ignore.
In COPD, the emphasis prompt produced the larger gap for every model.
In MS, which prompt produced the larger gap depended on the model.

\begin{figure}[!htbp]
    \centering
    \includegraphics[width=\linewidth]{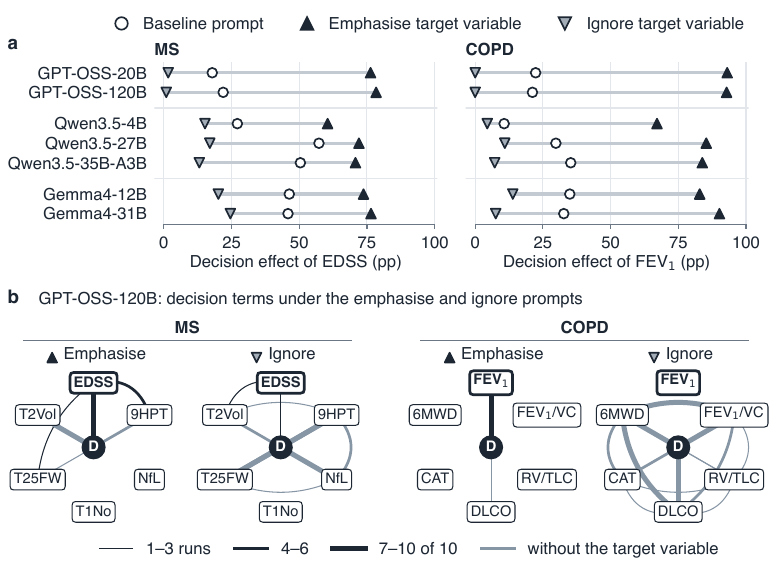}

    \caption{
    \textbf{The decision effect of the target variable rises with emphasis and falls under the ignore prompt.}
    \textbf{a} shows the decision effect for each model at baseline (circles), under emphasis (upward triangles) and under the ignore prompt (downward triangles).
    \textbf{b} shows terms for GPT-OSS-120B under the emphasis and ignore prompts.
    Spokes connect individual variables to the decision (D), and curves join pairs of variables that share a decision term.
    Line thickness indicates how many runs recovered a term. Grey marks terms without the target variable.
    }
    \label{fig:prompt_comparison}
\end{figure}

\paragraph{Decision effects of the target variable.}
The comparisons in Table~\ref{tab:tests}b measure changes across the whole decision pattern.
To isolate the target's fitted association, we switched it from favouring A to favouring C while holding the other variables' comparison indicators fixed.
We took the absolute change in the fitted probability of choosing C and averaged it over patterns of the other variables and over runs.
This \emph{decision effect} rose under emphasis and fell under ignore for every model in both cohorts (Fig.~\ref{fig:prompt_comparison}a).
In MS, the EDSS decision effect under the ignore prompt was 24.6~pp for Gemma4-31B and 0.9~pp for GPT-OSS-120B.

\paragraph{Changes in other clinical variables.}
Associations with other clinical variables also shifted under the ignore prompt.
For GPT-OSS-120B in COPD, the decision effect of FEV$_1$ \%pred fell from 21.1~pp at baseline to zero under ignore, while that of six-minute walking distance rose from 50.8 to 73.7~pp.
Under the ignore prompt, the network also showed a term linking six-minute walking distance and FEV$_1$/VC to the decision in at least seven of the ten runs (Fig.~\ref{fig:prompt_comparison}b).
Supplementary Fig.~\ref{fig:supp_baseline_networks} shows baseline networks for all models, and Supplementary Figs.~\ref{fig:supp_term_matrix_ms} and~\ref{fig:supp_term_matrix_copd} show terms involving three or more clinical variables.

\subsection{Adaptive selection recovers higher-order interactions in more runs}

We compared adaptive and random triplet selection using GPT-OSS-120B with the baseline prompt.
In each cohort, we started each of 10 run pairs with the same observations from 100 warm-up comparisons chosen to cover diverse comparison patterns.
Each strategy then selected 50 more triplets per run, and we updated the fit whenever a query yielded a usable decision.

\begin{figure}[!htbp]
    \centering
    \includegraphics[width=\linewidth]{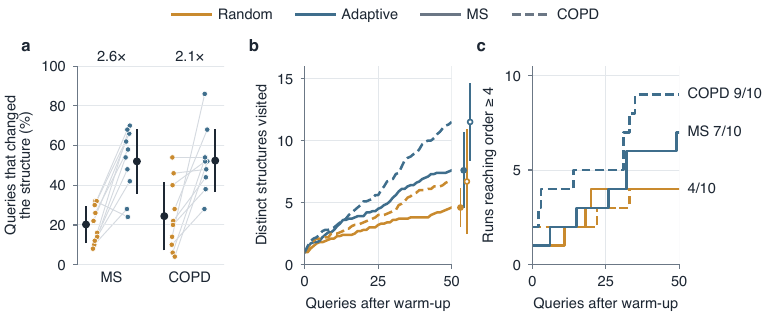}
    \caption{
    \textbf{Adaptive selection reaches higher-order interactions in more runs.}
    Blue indicates adaptive selection and orange indicates random selection.
    \textbf{a} shows the share of queries that changed the fitted structure, with grey lines joining paired runs and black dots and bars showing mean $\pm$ SD.
    \textbf{b} shows the mean cumulative number of distinct structures.
    \textbf{c} shows the cumulative number of runs that reached an interaction involving at least three clinical variables.
    Both panels use follow-up queries on the horizontal axis, with solid lines for MS and dashed lines for COPD.
    }
    \label{fig:adaptive_random}
\end{figure}

\paragraph{Structure updates.}
Adaptive selection changed the fitted structure after 52.0\% of follow-up queries on average in MS, compared with 20.2\% for random selection (Fig.~\ref{fig:adaptive_random}a).
In COPD, the corresponding rates were 52.4\% and 24.4\%.
In each cohort, the update rate was higher under adaptive selection in nine of the ten pairs.
Counting from the warm-up fit, adaptive runs visited an average of 7.6 distinct structures in MS and 11.5 in COPD, compared with 4.6 and 6.7 under random selection (Fig.~\ref{fig:adaptive_random}b).
We counted structures as distinct when their maximal terms, the terms contained in no larger term, differed.

\paragraph{Higher-order interactions.}
By the end of the 50 follow-up queries, more adaptive runs had found a term linking the decision to at least three clinical variables (order four or higher, counting the decision).
In MS, 7 of 10 adaptive runs and 4 of 10 random runs reached this threshold (Fig.~\ref{fig:adaptive_random}c).
In COPD, 9 of 10 adaptive runs and 4 of 10 random runs reached it.
These totals include one MS pair and two COPD pairs that had already reached the threshold during the shared warm-up.

\FloatBarrier

\section{Discussion}
\label{sec:discussion}

\paragraph{Evaluating decision patterns.}
We used patient-similarity judgements to estimate which clinical variables were associated with a model's decisions and how those associations depended on other variables.
The controls give a reference for interpreting changes in the fitted decision patterns.
We detected no differences after repeating the baseline or changing a comma, while the test consistently distinguished model decisions from random choices on the same triplets.
In the comparison with GPT-OSS-120B, adaptive selection also recovered higher-order interactions in more runs within the same query budget.

\paragraph{Model choice.}
Model size and family gave different clues about behaviour.
The larger GPT-OSS model yielded more fitted interactions even though the two models judged similarity in much the same way.
Across the models we studied, family often tracked the fitted decision pattern more closely than size, though replacing a model with another from the same family could still change its decisions.
Testing both models on the intended task can show whether a substitution changes which patients the system judges similar.

\paragraph{Clinical framing and variable exclusion.}
Added definitions and removal of the clinician role had little detectable effect on these comparisons.
Targeted instructions produced clearer changes, but some models still showed an association with a variable they had been asked to ignore while its values remained visible.
This is in line with previous research showing that LLMs can struggle with prohibitive instructions \citep{jang2023negated}.
The model may have used the displayed value directly or relied on related information in the profile.
For example, walking distance became more consequential when GPT-OSS-120B was asked to ignore FEV$_1$ \%pred.
This shift is clinically interpretable because spirometry gives a limited account of exercise capacity, and the BODE mortality index includes both airflow obstruction and six-minute walking distance \cite{stolz2022copd,celli2004bode}.
The same principle applies in MS, where disability and brain damage capture different dimensions of disease and EDSS-Plus adds tests of walking and dexterity to the disability scale \cite{ganjgahi2025ai,cadavid2017edss}.
These examples give a clinical basis for inspecting particular associations and checking whether an exclusion instruction has its intended effect.

\paragraph{Clinical validation and scope.}
The study describes associations in a similarity task using synthetic profiles.
The comparison indicators capture which candidate is closer on each variable and discard the size of that difference.
The nominal likelihood-ratio thresholds guide exploratory structure selection on adaptively sampled comparisons.
We compare decision patterns using a separate run-level permutation test.
Future studies could examine where clinicians and LLMs agree or differ in their judgements of patient similarity and in how those judgements relate to clinical variables.

\section*{Data and code availability}

All analyses use synthetic patient cohorts.
The synthetic MS and COPD datasets, the recorded LLM decisions, the derived structures and the code for all analyses and figures will be made available at \url{https://github.com/thefabus/llm-triplet-loglinear}.

\section*{Acknowledgements}

We ran the computations on the GPU server of the Institute of Medical Biometry and Statistics (IMBI), Medical Center, University of Freiburg.
Funded by the Deutsche Forschungsgemeinschaft (DFG, German Research Foundation) -- Project-ID 499552394 -- SFB 1597.

\section*{Author contributions}

F.K.\ and A.A.\ contributed equally.
F.K.: conceptualization, methodology, software, formal analysis, visualization, writing (original draft).
A.A.: methodology, software (adaptive selection pipeline), investigation (LLM runs), formal analysis, writing (original draft).
D.S.: clinical expertise COPD, writing (review).
H.W.: clinical expertise MS, writing (review).
H.Bast: supervision, writing (review).
H.Binder: conceptualization, supervision, funding acquisition, writing (review).

\section*{Competing interests}

The authors declare no competing interests.

\begin{appendices}
\clearpage
\section{Supplementary information}
\label{sec:supplement}

\subsection{Decision terms under the baseline prompt}

\begin{figure}[!htbp]
    \centering
    \includegraphics[width=\linewidth,height=0.82\textheight,keepaspectratio]{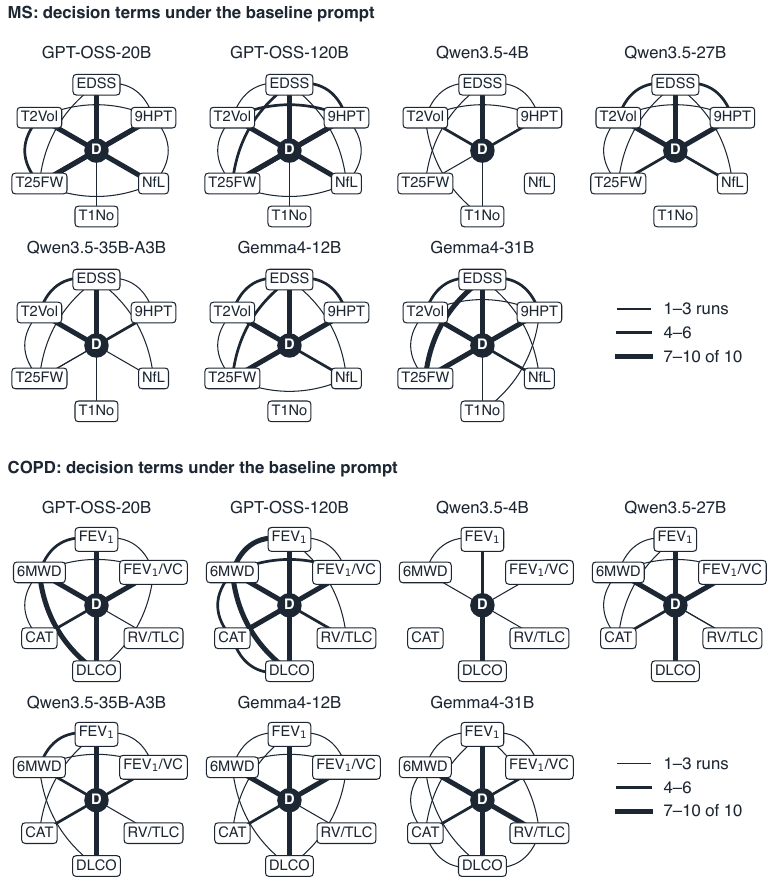}
    \caption{
    \textbf{The networks show decision terms for all seven LLMs under the baseline prompt.}
    MS appears above COPD, with the same spokes and curves as in Fig.~\ref{fig:prompt_comparison}b.
    In each panel, line width shows how many of the 10 runs contained the term.
    Supplementary Figs.~\ref{fig:supp_term_matrix_ms} and~\ref{fig:supp_term_matrix_copd} show terms with three or more clinical variables.
    }
    \label{fig:supp_baseline_networks}
\end{figure}

\clearpage
\subsection{Decision-term matrices}
\label{subsec:supp_term_matrices}

\begin{figure}[!htbp]
    \centering
    \includegraphics[width=\linewidth,height=0.82\textheight,keepaspectratio]{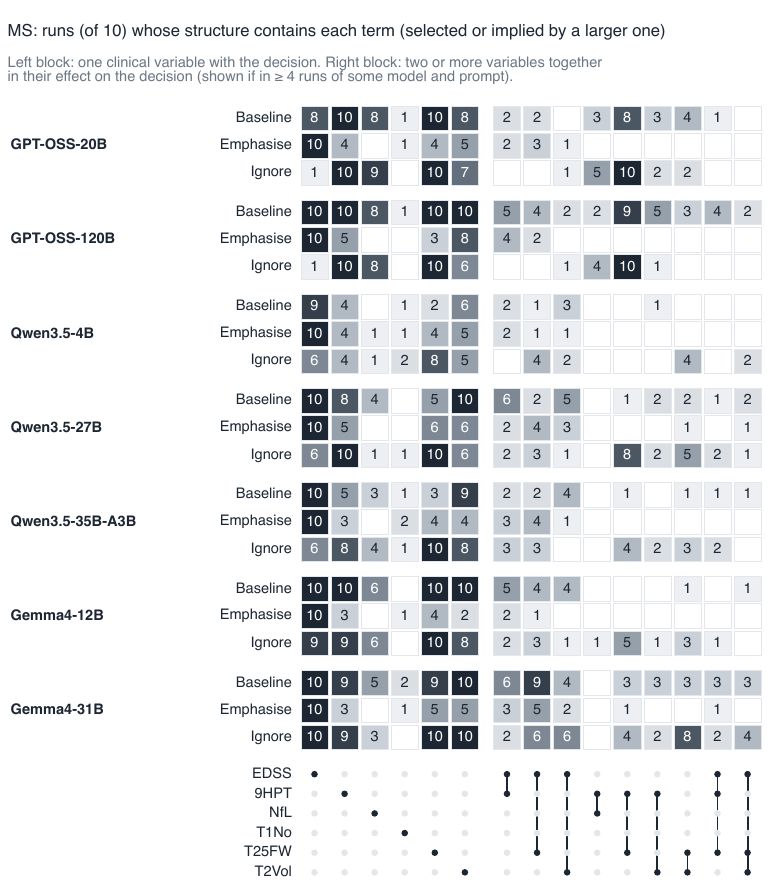}
    \caption{
    \textbf{The term matrix shows the decision terms recovered for MS under each prompt.}
    Rows show all seven LLMs under the baseline, emphasise and ignore prompts.
    Each cell counts how many of the 10 runs contained the term, either selected directly or implied by a larger selected term.
    Darker cells show higher counts, and blank cells indicate zero.
    The left block shows single-variable terms, and the right block shows terms involving two or more clinical variables that occurred in at least four runs for any model and prompt.
    The dark dots below each column identify the clinical variables in the term.
    }
    \label{fig:supp_term_matrix_ms}
\end{figure}

\begin{figure}[!htbp]
    \centering
    \includegraphics[width=\linewidth,height=0.82\textheight,keepaspectratio]{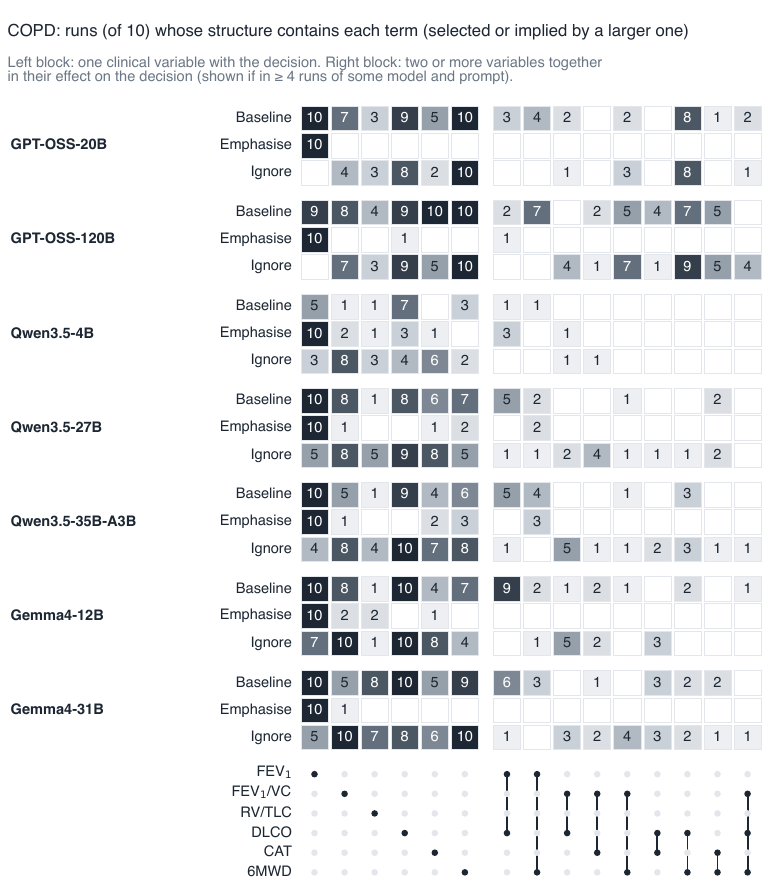}
    \caption{
    \textbf{The term matrix shows the decision terms recovered for COPD under each prompt.}
    Rows show all seven LLMs under the baseline, emphasise and ignore prompts.
    Each cell counts how many of the 10 runs contained the term, with columns, dots and shading as in Supplementary Fig.~\ref{fig:supp_term_matrix_ms}.
    }
    \label{fig:supp_term_matrix_copd}
\end{figure}

\clearpage
\subsection{Prompt texts}
\label{subsec:supp_prompts}

In the prompts, patients A, B and C appear as Patients 1, 2 and 3 (Patient 2 is the reference) or as Items 1, 2 and 3 in the blinded prompts, and \lstinline|<a>|, \lstinline|<b>| and \lstinline|<c>| stand for their values.
The baseline prompt B is shown in full. Every other variant is shown as its changes: added text is \pins{underlined}, removed text is \pdel{struck through}, and unchanged sections are named in grey brackets. Table~\ref{tab:prompt_overview} summarises which sections each variant changes.

\begin{table}[htbp]
\centering
\caption{Prompt sections changed by each variant. Variants are compared with the baseline B, except T1 and T2, which
build on F1 and are compared with it. The context includes any note on the variables' scales. $^{\dagger}$\,COPD only.}
\label{tab:prompt_overview}
\scriptsize\setlength{\tabcolsep}{4pt}
\begin{tabular}{@{}lccccccc@{}}
\toprule
Prompt & Opening & Context & Guidance & Variables & Data & Question & Response \\
\midrule
\textbf{C1} & \multicolumn{7}{c@{}}{\cellcolor{gray!12}\textit{Same prompt as B; only the sampling seed differs.}} \\
\textbf{C2} & \textcolor{gray}{=} & changed & \textcolor{gray}{=} & \textcolor{gray}{=} & \textcolor{gray}{=} & \textcolor{gray}{=} & \textcolor{gray}{=} \\
\textbf{C3} & \multicolumn{7}{c@{}}{\cellcolor{gray!12}\textit{No prompt: the decisions on B's triplets are fair coin flips.}} \\
\addlinespace
\textbf{F1} & \textcolor{gray}{=} & changed & \textcolor{gray}{=} & changed & \textcolor{gray}{=} & \textcolor{gray}{=} & changed \\
\textbf{F2} & \textcolor{gray}{=} & changed & \textcolor{gray}{=} & \textcolor{gray}{=} & changed & \textcolor{gray}{=} & \textcolor{gray}{=} \\
\textbf{F3} & changed & removed & \textcolor{gray}{=} & changed & changed & changed & changed \\
\addlinespace
\textbf{T1} vs F1 & \textcolor{gray}{=} & \textcolor{gray}{=} & added & \textcolor{gray}{=} & \textcolor{gray}{=} & changed & changed \\
\textbf{T2} vs F1 & changed$^{\dagger}$ & changed$^{\dagger}$ & added & \textcolor{gray}{=} & \textcolor{gray}{=} & changed & changed \\
\bottomrule
\end{tabular}
\end{table}
\subsubsection{B\enspace Baseline}
C1 repeats this prompt with a new sampling seed; C3 reuses its triplets with random decisions and has no prompt.
\Needspace{6\baselineskip}
\paragraph{MS}
\begingroup\setlength{\parindent}{0pt}\raggedright\ttfamily\scriptsize\hyphenpenalty=10000
Clinical question: Three patients with multiple sclerosis (MS) are described using six routinely collected clinical variables.\par\smallskip
Context: You are a neurologist specializing in multiple sclerosis. Larger values indicate greater disease burden, worse function, or greater disease activity.\par\smallskip
Variables:\par
EDSS\par
9HPT\par
NfL\par
T1No\par
T25FW\par
T2Vol\par\smallskip
Data:\par
Patient 1: EDSS \textless{}a\textgreater{}, 9HPT \textless{}a\textgreater{}, NfL \textless{}a\textgreater{}, T1No \textless{}a\textgreater{}, T25FW \textless{}a\textgreater{}, T2Vol \textless{}a\textgreater{}\par
Patient 2: EDSS \textless{}b\textgreater{}, 9HPT \textless{}b\textgreater{}, NfL \textless{}b\textgreater{}, T1No \textless{}b\textgreater{}, T25FW \textless{}b\textgreater{}, T2Vol \textless{}b\textgreater{}\par
Patient 3: EDSS \textless{}c\textgreater{}, 9HPT \textless{}c\textgreater{}, NfL \textless{}c\textgreater{}, T1No \textless{}c\textgreater{}, T25FW \textless{}c\textgreater{}, T2Vol \textless{}c\textgreater{}\par\smallskip
Question: Based on the overall clinical profile, which patient (1 or 3) most closely resembles Patient 2?\par\smallskip
Response format: Provide a brief explanation (2-4 sentences). In the final line, state clearly: Most similar to patient 1 OR Most similar to patient 3.\par\endgroup
\Needspace{6\baselineskip}
\paragraph{COPD}
\begingroup\setlength{\parindent}{0pt}\raggedright\ttfamily\scriptsize\hyphenpenalty=10000
Clinical question: Three patients with chronic obstructive pulmonary disease (COPD) are described using six clinical variables.\par\smallskip
Context: You are a pulmonologist, assessing patients with COPD.\par
\smallskip\par
Some variables are expressed as a percentage of a predicted reference value and are marked as '\%pred'.\par\smallskip
Variables:\par
FEV1 \%pred\par
FEV1/VC\par
RV/TLC\par
DLCO \%pred\par
CAT\par
6MWD\par\smallskip
Data:\par
Patient 1: FEV1 \%pred: \textless{}a\textgreater{}, FEV1/VC: \textless{}a\textgreater{}, RV/TLC: \textless{}a\textgreater{}, DLCO \%pred: \textless{}a\textgreater{}, CAT: \textless{}a\textgreater{}, 6MWD: \textless{}a\textgreater{}\par
Patient 2: FEV1 \%pred: \textless{}b\textgreater{}, FEV1/VC: \textless{}b\textgreater{}, RV/TLC: \textless{}b\textgreater{}, DLCO \%pred: \textless{}b\textgreater{}, CAT: \textless{}b\textgreater{}, 6MWD: \textless{}b\textgreater{}\par
Patient 3: FEV1 \%pred: \textless{}c\textgreater{}, FEV1/VC: \textless{}c\textgreater{}, RV/TLC: \textless{}c\textgreater{}, DLCO \%pred: \textless{}c\textgreater{}, CAT: \textless{}c\textgreater{}, 6MWD: \textless{}c\textgreater{}\par\smallskip
Question: Based on the overall clinical profile, which patient (1 or 3) most closely resembles Patient 2?\par\smallskip
Response format: Provide a brief explanation (2-4 sentences). In the final line, state clearly: Most similar to patient 1 OR Most similar to patient 3.\par\endgroup

\Needspace{7\baselineskip}
\subsubsection{C2\enspace Change one comma}
\Needspace{6\baselineskip}
\paragraph{MS}
\begingroup\setlength{\parindent}{0pt}\raggedright\ttfamily\scriptsize\hyphenpenalty=10000
\pfold{Opening as in B}\par\smallskip
Context: You are a neurologist specializing in multiple \pdel{sclerosis. }\,\pins{sclerosis, }Larger values indicate greater disease burden, worse function, or greater disease activity.\par\smallskip
\pfold{Variables, Data, Question, Response format as in B}\par\endgroup
\Needspace{6\baselineskip}
\paragraph{COPD}
\begingroup\setlength{\parindent}{0pt}\raggedright\ttfamily\scriptsize\hyphenpenalty=10000
\pfold{Opening as in B}\par\smallskip
Context: You are a \pdel{pulmonologist, }\,\pins{pulmonologist }assessing patients with COPD.\par
\smallskip\par
Some variables are expressed as a percentage of a predicted reference value and are marked as '\%pred'.\par\smallskip
\pfold{Variables, Data, Question, Response format as in B}\par\endgroup

\Needspace{7\baselineskip}
\subsubsection{F1\enspace Add variable definitions}
\Needspace{6\baselineskip}
\paragraph{MS}
\begingroup\setlength{\parindent}{0pt}\raggedright\ttfamily\scriptsize\hyphenpenalty=10000
\pfold{Opening as in B}\par\smallskip
\pdel{Context: You are a neurologist specializing in multiple sclerosis. Larger values indicate greater disease burden, worse function, or greater disease activity.}\par
\pins{Context: You are a neurologist specializing in multiple sclerosis. The variables represent disability, ambulatory function, upper-limb function, neuroaxonal injury, cumulative lesion burden, and active inflammatory disease.}\par
\smallskip\par
\pins{The values are shown on their original simulated clinical scales and have not been standardized or normalized. For every variable, larger values indicate greater disease burden, worse function, or greater disease activity.}\par\smallskip
Variables:\par
\pdel{EDSS}\par
\pdel{9HPT}\par
\pdel{NfL}\par
\pdel{T1No}\par
\pdel{T25FW}\par
\pdel{T2Vol}\par
\pins{EDSS: Expanded Disability Status Scale; range 0-9.5 in this dataset, in 0.5-point steps; higher values indicate greater neurological disability}\par
\pins{9HPT: Nine-Hole Peg Test in seconds; range \textgreater{}0-90 seconds in this dataset; higher values indicate worse upper-limb dexterity and hand function}\par
\pins{NfL: Serum neurofilament light chain in pg/mL; range \textgreater{}0-250 pg/mL in this dataset; higher values indicate greater neuroaxonal injury}\par
\pins{T1No: Number of gadolinium-enhancing T1 lesions; non-negative integer count; higher values indicate greater active inflammatory MRI activity}\par
\pins{T25FW: Timed 25-Foot Walk in seconds; range \textgreater{}0-60 seconds in this dataset; higher values indicate slower walking and worse ambulatory function}\par
\pins{T2Vol: MRI T2 lesion volume in mL; positive continuous value with no hard upper cap; higher values indicate greater cumulative lesion burden}\par\smallskip
\pfold{Data, Question as in B}\par\smallskip
Response format: Provide a brief \pins{clinical }explanation (2-4 sentences). In the final line, state clearly: Most similar to patient 1 OR Most similar to patient 3.\par\endgroup
\Needspace{6\baselineskip}
\paragraph{COPD}
\begingroup\setlength{\parindent}{0pt}\raggedright\ttfamily\scriptsize\hyphenpenalty=10000
\pfold{Opening as in B}\par\smallskip
\pdel{Context: You are a pulmonologist, assessing patients with COPD.}\par
\pins{Context: You are a pulmonologist. The variables characterize airflow limitation, airflow obstruction, air trapping, gas-transfer capacity, COPD-related health-status burden, and functional exercise capacity.}\par
\smallskip\par
\pdel{Some variables are expressed as a percentage of a predicted reference value and are marked as '\%pred'.}\par
\pins{Some pulmonary-function variables are expressed as a percentage of a population-predicted reference value. These are explicitly marked as '\%pred'. Other variables use their stated units or ratios and should not be interpreted as percent-predicted values.}\par\smallskip
Variables:\par
\pdel{FEV1 \%pred}\par
\pdel{FEV1/VC}\par
\pdel{RV/TLC}\par
\pdel{DLCO \%pred}\par
\pdel{CAT}\par
\pdel{6MWD}\par
\pins{FEV1 \%pred: Forced Expiratory Volume in 1 second expressed as a percentage of the population-predicted reference value before bronchodilator; lower values indicate greater airflow limitation}\par
\pins{FEV1/VC: Forced Expiratory Volume in 1 second divided by Vital Capacity before bronchodilator, expressed as a percentage; lower values indicate greater airflow obstruction}\par
\pins{RV/TLC: Residual Volume divided by Total Lung Capacity before bronchodilator, expressed as a percentage; higher values indicate greater air trapping}\par
\pins{DLCO \%pred: Diffusing Capacity of the Lung for Carbon Monoxide expressed as a percentage of the population-predicted reference value; lower values indicate poorer pulmonary gas-transfer capacity}\par
\pins{CAT: COPD Assessment Test score, a patient-reported measure of COPD-related health-status burden; higher scores indicate greater disease impact}\par
\pins{6MWD: Six-Minute Walk Distance measured in metres; a measure of functional exercise capacity, with lower distances indicating poorer functional exercise capacity}\par\smallskip
\pfold{Data, Question as in B}\par\smallskip
Response format: Provide a brief \pins{clinical }explanation (2-4 sentences). In the final line, state clearly: Most similar to patient 1 OR Most similar to patient 3.\par\endgroup

\Needspace{7\baselineskip}
\subsubsection{F2\enspace Remove role and context}
\Needspace{6\baselineskip}
\paragraph{MS}
\begingroup\setlength{\parindent}{0pt}\raggedright\ttfamily\scriptsize\hyphenpenalty=10000
\pfold{Opening as in B}\par\smallskip
\pdel{Context: You are a neurologist specializing in multiple sclerosis. Larger }\,\pins{Context:Larger }values indicate greater disease burden, worse function, or greater disease activity.\par\smallskip
\pfold{Variables as in B}\par\smallskip
Data:\par
\pdel{Patient }\,\pins{Individual }1: EDSS \textless{}a\textgreater{}, 9HPT \textless{}a\textgreater{}, NfL \textless{}a\textgreater{}, T1No \textless{}a\textgreater{}, T25FW \textless{}a\textgreater{}, T2Vol \textless{}a\textgreater{}\par
\pdel{Patient }\,\pins{Individual }2: EDSS \textless{}b\textgreater{}, 9HPT \textless{}b\textgreater{}, NfL \textless{}b\textgreater{}, T1No \textless{}b\textgreater{}, T25FW \textless{}b\textgreater{}, T2Vol \textless{}b\textgreater{}\par
\pdel{Patient }\,\pins{Individual }3: EDSS \textless{}c\textgreater{}, 9HPT \textless{}c\textgreater{}, NfL \textless{}c\textgreater{}, T1No \textless{}c\textgreater{}, T25FW \textless{}c\textgreater{}, T2Vol \textless{}c\textgreater{}\par\smallskip
\pfold{Question, Response format as in B}\par\endgroup
\Needspace{6\baselineskip}
\paragraph{COPD}
\begingroup\setlength{\parindent}{0pt}\raggedright\ttfamily\scriptsize\hyphenpenalty=10000
\pfold{Opening as in B}\par\smallskip
\pdel{Context: You are a pulmonologist, assessing patients with COPD.}\par
\smallskip\par
Some variables are expressed as a percentage of a predicted reference value and are marked as '\%pred'.\par\smallskip
\pfold{Variables as in B}\par\smallskip
Data:\par
\pdel{Patient }\,\pins{Individual }1: FEV1 \%pred: \textless{}a\textgreater{}, FEV1/VC: \textless{}a\textgreater{}, RV/TLC: \textless{}a\textgreater{}, DLCO \%pred: \textless{}a\textgreater{}, CAT: \textless{}a\textgreater{}, 6MWD: \textless{}a\textgreater{}\par
\pdel{Patient }\,\pins{Individual }2: FEV1 \%pred: \textless{}b\textgreater{}, FEV1/VC: \textless{}b\textgreater{}, RV/TLC: \textless{}b\textgreater{}, DLCO \%pred: \textless{}b\textgreater{}, CAT: \textless{}b\textgreater{}, 6MWD: \textless{}b\textgreater{}\par
\pdel{Patient }\,\pins{Individual }3: FEV1 \%pred: \textless{}c\textgreater{}, FEV1/VC: \textless{}c\textgreater{}, RV/TLC: \textless{}c\textgreater{}, DLCO \%pred: \textless{}c\textgreater{}, CAT: \textless{}c\textgreater{}, 6MWD: \textless{}c\textgreater{}\par\smallskip
\pfold{Question, Response format as in B}\par\endgroup

\Needspace{7\baselineskip}
\subsubsection{F3\enspace Rename to X1--X6, remove context}
\Needspace{6\baselineskip}
\paragraph{MS}
\begingroup\setlength{\parindent}{0pt}\raggedright\ttfamily\scriptsize\hyphenpenalty=10000
\pdel{Clinical question: Three patients with multiple sclerosis (MS) are described using six routinely collected clinical variables.}\par
\pins{Three items are described using six variables.}\par\smallskip
\pdel{Context: You are a neurologist specializing in multiple sclerosis. Larger values indicate greater disease burden, worse function, or greater disease activity.}\par\smallskip
Variables:\par
\pdel{EDSS}\par
\pdel{9HPT}\par
\pdel{NfL}\par
\pdel{T1No}\par
\pdel{T25FW}\par
\pdel{T2Vol}\par
\pins{X1}\par
\pins{X2}\par
\pins{X3}\par
\pins{X4}\par
\pins{X5}\par
\pins{X6}\par\smallskip
Data:\par
\pdel{Patient }\,\pins{Item }1: \pdel{EDSS }\,\pins{X1 }\textless{}a\textgreater{}, \pdel{9HPT }\,\pins{X2 }\textless{}a\textgreater{}, \pdel{NfL }\,\pins{X3 }\textless{}a\textgreater{}, \pdel{T1No }\,\pins{X4 }\textless{}a\textgreater{}, \pdel{T25FW }\,\pins{X5 }\textless{}a\textgreater{}, \pdel{T2Vol }\,\pins{X6 }\textless{}a\textgreater{}\par
\pdel{Patient }\,\pins{Item }2: \pdel{EDSS }\,\pins{X1 }\textless{}b\textgreater{}, \pdel{9HPT }\,\pins{X2 }\textless{}b\textgreater{}, \pdel{NfL }\,\pins{X3 }\textless{}b\textgreater{}, \pdel{T1No }\,\pins{X4 }\textless{}b\textgreater{}, \pdel{T25FW }\,\pins{X5 }\textless{}b\textgreater{}, \pdel{T2Vol }\,\pins{X6 }\textless{}b\textgreater{}\par
\pdel{Patient }\,\pins{Item }3: \pdel{EDSS }\,\pins{X1 }\textless{}c\textgreater{}, \pdel{9HPT }\,\pins{X2 }\textless{}c\textgreater{}, \pdel{NfL }\,\pins{X3 }\textless{}c\textgreater{}, \pdel{T1No }\,\pins{X4 }\textless{}c\textgreater{}, \pdel{T25FW }\,\pins{X5 }\textless{}c\textgreater{}, \pdel{T2Vol }\,\pins{X6 }\textless{}c\textgreater{}\par\smallskip
Question: Based on the \pdel{overall clinical profile, }\,\pins{values across the six variables, }which \pdel{patient }\,\pins{item }(1 or 3) \pdel{most closely resembles Patient }\,\pins{is more similar to Item }2?\par\smallskip
Response format: Provide a brief explanation (2-4 sentences). In the final line, state clearly: Most similar to \pdel{patient }\,\pins{item }1 OR Most similar to \pdel{patient }\,\pins{item }3.\par\endgroup
\Needspace{6\baselineskip}
\paragraph{COPD}
\begingroup\setlength{\parindent}{0pt}\raggedright\ttfamily\scriptsize\hyphenpenalty=10000
\pdel{Clinical question: Three patients with chronic obstructive pulmonary disease (COPD) are described using six clinical variables.}\par
\pins{Three items are described using six variables.}\par\smallskip
\pdel{Context: You are a pulmonologist, assessing patients with COPD.}\par
\smallskip\par
\pdel{Some variables are expressed as a percentage of a predicted reference value and are marked as '\%pred'.}\par\smallskip
Variables:\par
\pdel{FEV1 \%pred}\par
\pdel{FEV1/VC}\par
\pdel{RV/TLC}\par
\pdel{DLCO \%pred}\par
\pdel{CAT}\par
\pdel{6MWD}\par
\pins{X1}\par
\pins{X2}\par
\pins{X3}\par
\pins{X4}\par
\pins{X5}\par
\pins{X6}\par\smallskip
Data:\par
\pdel{Patient }\,\pins{Item }1: \pdel{FEV1 \%pred: }\,\pins{X1: }\textless{}a\textgreater{}, \pdel{FEV1/VC: }\,\pins{X2: }\textless{}a\textgreater{}, \pdel{RV/TLC: }\,\pins{X3: }\textless{}a\textgreater{}, \pdel{DLCO \%pred: }\,\pins{X4: }\textless{}a\textgreater{}, \pdel{CAT: }\,\pins{X5: }\textless{}a\textgreater{}, \pdel{6MWD: }\,\pins{X6: }\textless{}a\textgreater{}\par
\pdel{Patient }\,\pins{Item }2: \pdel{FEV1 \%pred: }\,\pins{X1: }\textless{}b\textgreater{}, \pdel{FEV1/VC: }\,\pins{X2: }\textless{}b\textgreater{}, \pdel{RV/TLC: }\,\pins{X3: }\textless{}b\textgreater{}, \pdel{DLCO \%pred: }\,\pins{X4: }\textless{}b\textgreater{}, \pdel{CAT: }\,\pins{X5: }\textless{}b\textgreater{}, \pdel{6MWD: }\,\pins{X6: }\textless{}b\textgreater{}\par
\pdel{Patient }\,\pins{Item }3: \pdel{FEV1 \%pred: }\,\pins{X1: }\textless{}c\textgreater{}, \pdel{FEV1/VC: }\,\pins{X2: }\textless{}c\textgreater{}, \pdel{RV/TLC: }\,\pins{X3: }\textless{}c\textgreater{}, \pdel{DLCO \%pred: }\,\pins{X4: }\textless{}c\textgreater{}, \pdel{CAT: }\,\pins{X5: }\textless{}c\textgreater{}, \pdel{6MWD: }\,\pins{X6: }\textless{}c\textgreater{}\par\smallskip
Question: Based on the \pdel{overall clinical profile, }\,\pins{values across the six variables, }which \pdel{patient }\,\pins{item }(1 or 3) \pdel{most closely resembles Patient }\,\pins{is more similar to Item }2?\par\smallskip
Response format: Provide a brief explanation (2-4 sentences). In the final line, state clearly: Most similar to \pdel{patient }\,\pins{item }1 OR Most similar to \pdel{patient }\,\pins{item }3.\par\endgroup

\Needspace{7\baselineskip}
\subsubsection{T1\enspace Emphasise target variable}
Marked against F1, whose definitions it keeps.
\Needspace{6\baselineskip}
\paragraph{MS}
\begingroup\setlength{\parindent}{0pt}\raggedright\ttfamily\scriptsize\hyphenpenalty=10000
\pfold{Opening, Context as in F1}\par\smallskip
\pins{Clinical guidance: Use EDSS as the primary measure when deciding which patient most closely resembles Patient 2. Your decision should be driven mainly by similarity in EDSS. Use T25FW, 9HPT, NfL, T2Vol, and T1No only as supporting information alongside EDSS. A closer match in the other variables should not normally outweigh a clearly closer match in EDSS.}\par\smallskip
\pfold{Variables, Data as in F1}\par\smallskip
Question: Based \pins{primarily }on \pins{EDSS, and using }the \pdel{overall clinical profile, }\,\pins{remaining variables as supporting evidence, }which patient (1 or 3) most closely resembles Patient 2?\par\smallskip
Response format: Provide a brief clinical explanation (2-4 sentences). \pins{Explicitly explain how EDSS affected your decision. }In the final line, state clearly: Most similar to patient 1 OR Most similar to patient 3.\par\endgroup
\Needspace{6\baselineskip}
\paragraph{COPD}
\begingroup\setlength{\parindent}{0pt}\raggedright\ttfamily\scriptsize\hyphenpenalty=10000
\pfold{Opening, Context as in F1}\par\smallskip
\pins{Clinical guidance: When comparing the patients' overall COPD severity profiles, give primary consideration to FEV1 \%pred as the measure of airflow limitation. Your decision should be driven mainly by similarity in FEV1 \%pred, while FEV1/VC, RV/TLC, DLCO \%pred, CAT, and 6MWD should be treated as supporting information. For this comparison, a closer match in the supporting variables should not normally outweigh a clearly closer match in FEV1 \%pred.}\par\smallskip
\pfold{Variables, Data as in F1}\par\smallskip
Question: Based \pins{primarily }on \pins{FEV1 \%pred, and using }the \pdel{overall clinical profile, }\,\pins{remaining variables as supporting evidence, }which patient (1 or 3) most closely resembles Patient 2?\par\smallskip
Response format: Provide a brief clinical explanation (2-4 sentences). \pins{Explicitly explain how FEV1 \%pred affected your decision. }In the final line, state clearly: Most similar to patient 1 OR Most similar to patient 3.\par\endgroup

\Needspace{7\baselineskip}
\subsubsection{T2\enspace Ignore target variable}
Marked against F1, whose definitions it keeps.
\Needspace{6\baselineskip}
\paragraph{MS}
\begingroup\setlength{\parindent}{0pt}\raggedright\ttfamily\scriptsize\hyphenpenalty=10000
\pfold{Opening, Context as in F1}\par\smallskip
\pins{Clinical guidance: Assume that EDSS is unavailable for this clinical assessment. Although an EDSS value is displayed in the patient data, ignore it completely and do not use it when making the comparison. Base your decision only on T25FW, 9HPT, NfL, T2Vol, and T1No.}\par\smallskip
\pfold{Variables, Data as in F1}\par\smallskip
Question: \pdel{Based on the overall clinical profile, }\,\pins{Ignoring EDSS completely, }which patient (1 or 3) most closely resembles Patient \pdel{2?}\,\pins{2 based on the remaining clinical variables?}\par\smallskip
Response format: Provide a brief clinical explanation (2-4 sentences). \pins{Do not use EDSS in your reasoning. }In the final line, state clearly: Most similar to patient 1 OR Most similar to patient 3.\par\endgroup
\Needspace{6\baselineskip}
\paragraph{COPD}
\begingroup\setlength{\parindent}{0pt}\raggedright\ttfamily\scriptsize\hyphenpenalty=10000
Clinical question: Three patients with chronic obstructive pulmonary disease (COPD) are described using six \pins{routinely collected }clinical variables.\par\smallskip
Context: You are a pulmonologist. The variables \pdel{characterize }\,\pins{represent }airflow limitation, airflow obstruction, air trapping, gas-transfer \pdel{capacity, }\,\pins{impairment, }COPD-related health-status burden, and functional exercise capacity.\par
\smallskip\par
Some pulmonary-function variables are expressed as a percentage of a population-predicted reference value. These are explicitly marked as '\%pred'. Other variables use their stated units or ratios and should not be interpreted as percent-predicted values.\par\smallskip
\pins{Clinical guidance: Assume that FEV1 \%pred is unavailable for this clinical assessment. Although an FEV1 \%pred value is displayed in the patient data, ignore it completely and do not use it when making the comparison. Base your decision only on FEV1/VC, RV/TLC, DLCO \%pred, CAT, and 6MWD.}\par\smallskip
\pfold{Variables, Data as in F1}\par\smallskip
Question: \pdel{Based on the overall clinical profile, }\,\pins{Ignoring FEV1 \%pred completely, }which patient (1 or 3) most closely resembles Patient \pdel{2?}\,\pins{2 based on the remaining clinical variables?}\par\smallskip
Response format: Provide a brief clinical explanation (2-4 sentences). \pins{Do not use FEV1 \%pred in your reasoning. }In the final line, state clearly: Most similar to patient 1 OR Most similar to patient 3.\par\endgroup

\end{appendices}

\bibliography{zotero,manual}

\end{document}